\documentclass[pdflatex,sn-basic,iicol]{sn-jnl}
\usepackage{lmodern}
\usepackage{graphicx}%
\usepackage{multirow}%
\usepackage{amsmath,amssymb,amsfonts}%
\usepackage[title]{appendix}%
\usepackage{xcolor}%
\usepackage{textcomp}%
\usepackage{booktabs}%
\usepackage{xspace}%
\usepackage[table]{xcolor}
\usepackage{adjustbox} 

\newcommand{\method}{TiMo\xspace}

\begin{document}

\title[Timeline as Interface]{Timeline as Interface: Unified Text--Motion Generation and Understanding with Temporal Precision}

\author[1,2]{\fnm{Rong} \sur{Ou}}
\author[2]{\fnm{Baoze} \sur{Du}}
\author[2]{\fnm{Ye} \sur{Tian}}
\author[2]{\fnm{Ruoli} \sur{Dai}}
\author*[2]{\fnm{Lei} \sur{Han}}
\author*[1,2]{\fnm{Renjing} \sur{Xu}}
\affil[1]{\orgname{The Hong Kong University of Science and Technology (Guangzhou)}}
\affil[2]{\orgname{Noitom Robotics}} 

\abstract{We introduce \method, a unified text--motion model that uses a textual timeline, an ordered list of time-stamped segment descriptions, as the interface for both generating and understanding motion. Existing unified models mostly pair a whole clip with one caption or retrieve per-frame labels from a fixed vocabulary, and none can both generate segments at user-specified times and decompose an untrimmed sequence into free-form, time-stamped descriptions. The two directions are hard to serve with one network: understanding emits discrete tokens one by one, while timed generation needs continuous motion of a preset length. \method turns each layer of a pretrained Llama decoder into a Mixture-of-Transformers block. Motion enters as slots holding continuous latents of a frozen causal variational autoencoder; slots use a trainable copy of the layer weights, text keeps the frozen originals, and, inside the decoder, the modalities meet only in joint self-attention. For understanding, the language-model head decodes a timeline under a causal mask. For generation, the requested duration fixes the number of slots, each slot is conditioned on its segment, and a flow-matching head denoises all slots in parallel. On CompMo dense motion captioning, \method improves over DEMO by 98\% in SODA, 133\% in CIDEr and 46\% in localization F1, and an ablation attributes most of this margin to joint training. On the MTT benchmark of STMC, in its single-track form and without benchmark-specific training, \method generates each timeline in a single pass with per-segment retrieval accuracy comparable to methods that compose separately generated segments at test time.}


\maketitle

{\renewcommand{\thefootnote}{}\footnotetext{* Corresponding authors.}}

\begin{figure*}[t]
  \centering
  \includegraphics[width=\textwidth]{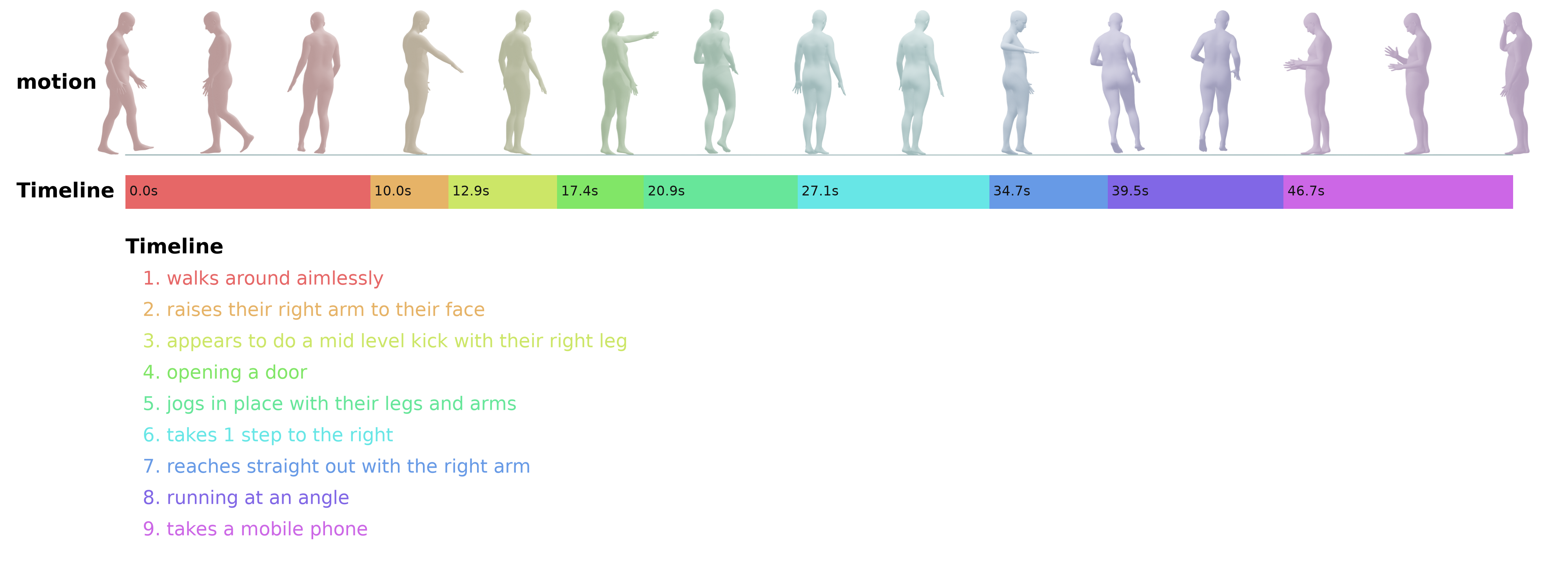}\\[-1pt]
  {\small (a) Generation: timeline $\rightarrow$ motion}\\[6pt]
  \includegraphics[width=\textwidth]{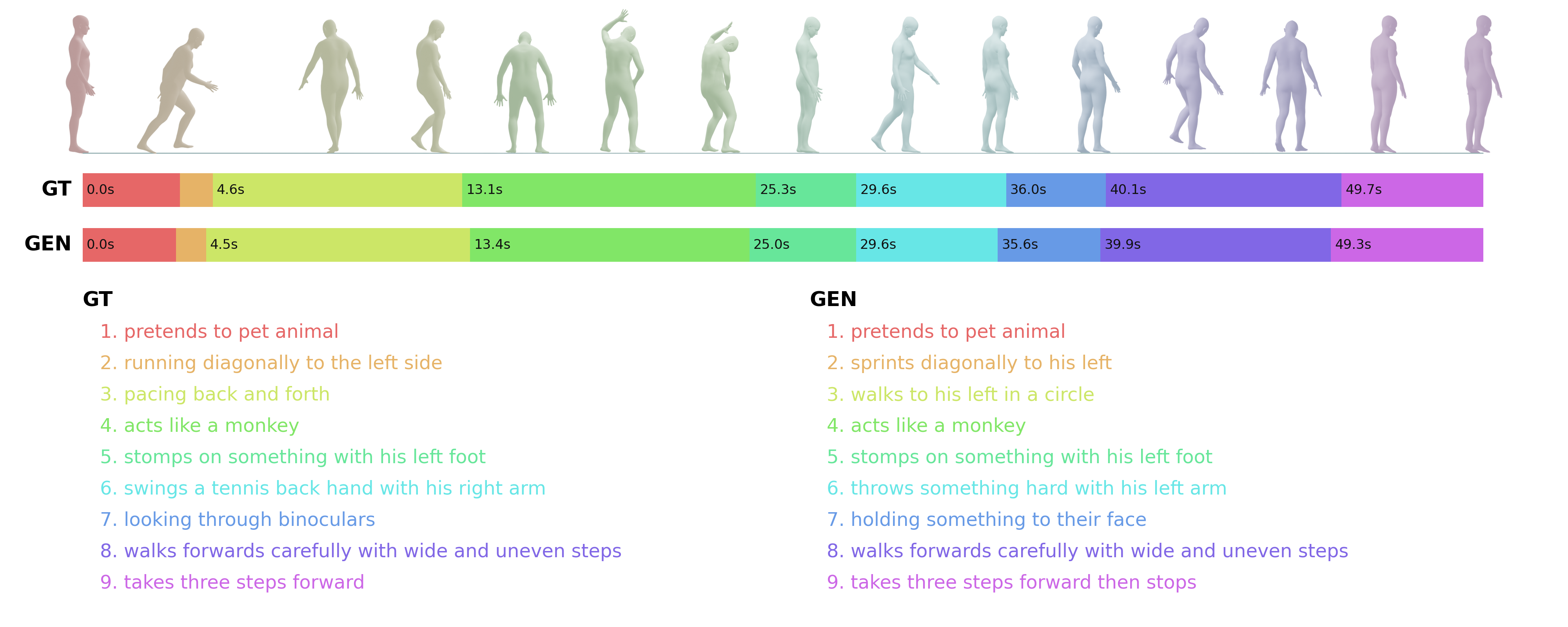}\\[-1pt]
  {\small (b) Understanding: motion $\rightarrow$ timeline}
  \caption{\method uses a textual timeline as the interface between text and motion in both directions. (a) Given a nine-segment timeline, \method generates the motion shown above it; each colored band marks the interval of one requested segment, labeled with its start time, and the numbered descriptions below are the input. (b) Given an untrimmed motion, the same model writes its timeline. The band and column marked GT are the reference timeline, and those marked GEN are the timeline predicted by \method. Rendered poses are sampled at regular intervals, with the color of each body matching the segment it falls in.}
  \label{fig:teaser}
\end{figure*}

\section{Introduction}
\label{sec:intro}

When people script or describe a long human motion, they usually write a timeline. An animator asks for a character that walks forward for four seconds, turns left, and sits down at 7.5\,s; an analyst reading an untrimmed motion capture wants the same kind of record back, a list of what happened and when. Text-to-motion generation~\citep{guo2022humanml3d,tevet2023mdm,guo2024momask} and motion captioning have both advanced quickly, and a growing line of work serves the two directions with one model built on a language model~\citep{jiang2023motiongpt,wu2025mgmotionllm,zhu2026motiongpt3,li2026llamo}. These unified models, however, mostly map a whole clip to a single caption. Time is largely absent from their interface, so the user cannot tell the model when each action should happen, and the model cannot report when each action did happen.

Temporal precision has so far been studied on one side at a time. For generation, STMC~\citep{petrovich2024stmc} composes per-segment prompts placed on a multi-track timeline, and Kimodo~\citep{rempe2026kimodo} combines a text prompt with keyframes, waypoints, and paths placed at specific frames. For understanding, DEMO~\citep{xu2026demo} introduced dense motion captioning together with the CompMo benchmark, in which a language model reads an untrimmed motion and writes time-stamped segment captions; the concurrent preprint FiGMo~\citep{markhorst2026figmo} attaches timestamp tokens to individual poses for the same purpose. Each of these models works in one direction only. UniMotion~\citep{li2025unimotion} comes closest to covering both, since it diffuses motion jointly with per-frame text embeddings. It converts those embeddings back to text by nearest-neighbor retrieval from a precomputed caption database, however, so its descriptions are limited to captions seen during training, and on CompMo it reaches a SODA score of 0.61 against 17.85 for DEMO~\citep{xu2026demo}.

Adding the timeline to a unified model takes more than a new prompt format, because the two directions pull the architecture in opposite ways. Understanding writes the timeline one token at a time, which is exactly what the causal decoder of a language model does. Timed generation has different requirements: the length of the output and the position of every segment are known before generation starts, and each frame has to agree with the frames on both sides of it. Existing unified models generate motion in the manner of text. MotionGPT~\citep{jiang2023motiongpt} and MG-MotionLLM~\citep{wu2025mgmotionllm} predict discrete VQ tokens, MotionGPT3~\citep{zhu2026motiongpt3} compresses the whole motion into a single latent vector, and LLaMo~\citep{li2026llamo} predicts continuous latents one at a time and decides when to stop with a learned exit head. In all of them the length of the output is predicted by the model, and nothing in the architecture ties a requested segment to its interval; a timeline could at most be added to the prompt.

We present \method (Figure~\ref{fig:teaser}), a unified model that uses the textual timeline as its interface in both directions. Its backbone is a Mixture-of-Transformers (MoT)~\citep{liang2025mot} built on a pretrained language model in the manner of LMFusion~\citep{shi2025lmfusion}. Every decoder layer keeps its frozen weights for text tokens and gains a trainable copy of the same weights for motion tokens, and inside the decoder the two modalities exchange information only through a joint self-attention over the mixed sequence. Because the text weights never change, the model behaves exactly like the base language model on text-only input. Motion enters as continuous latents of a frozen causal VAE, so no quantization is involved. Other unified motion models also give each modality its own weights~\citep{zhu2026motiongpt3,li2026llamo}; what sets \method apart is how it generates motion. The requested duration fixes the number of motion slots, and each slot is conditioned on the text of the timeline segment that covers it. An attention mask that is causal over text and bidirectional over motion, as in Transfusion~\citep{zhou2025transfusion}, lets the slots attend to one another, and a flow-matching head~\citep{lipman2023flow} predicts velocities for all slots together. The length of the output and the placement of each segment therefore come from the timeline rather than from a prediction. For understanding, the same backbone reads the motion under a causal mask and its language-model head writes the timeline. Both tasks are trained together on the same timeline--motion pairs. We expect this to help beyond sharing weights: because every slot is conditioned on the description of its own segment, the generation objective teaches the motion branch which parts of a motion belong to which segment, and this is the structure that captioning has to recover.

Our contributions are as follows.
\begin{itemize}
  \item We use the textual timeline as a shared interface for timeline-conditioned motion generation and dense motion captioning, and introduce \method, which performs both with one set of weights on a frozen 3B language model.
  \item We show how to generate motion non-autoregressively inside a Mixture-of-Transformers language model: slots whose number is set by the duration, per-slot segment conditioning, and a bidirectional flow-matching path fix the output length exactly and tie every slot to its segment, while the same backbone still decodes timelines causally. 

  \item On CompMo, \method improves dense motion captioning over DEMO by 98\% in SODA, 133\% in CIDEr, and 46\% in localization F1, using a 3B base model where DEMO uses an 8B one, and it improves every captioning metric on H3D\,$\cap$\,BABEL as well. Ablations indicate that this margin depends on training generation and understanding in one shared decoder: captioning alone, or two separate models that share only the motion VAE, stay close to DEMO. On the single-track version of the MTT benchmark of STMC, the same model, without benchmark-specific training, generates each timeline in a single pass with per-segment retrieval accuracy comparable to test-time composition methods.
\end{itemize}

\section{Method}
\label{sec:method}

\begin{figure*}[t]
  \centering
  \includegraphics[width=\textwidth]{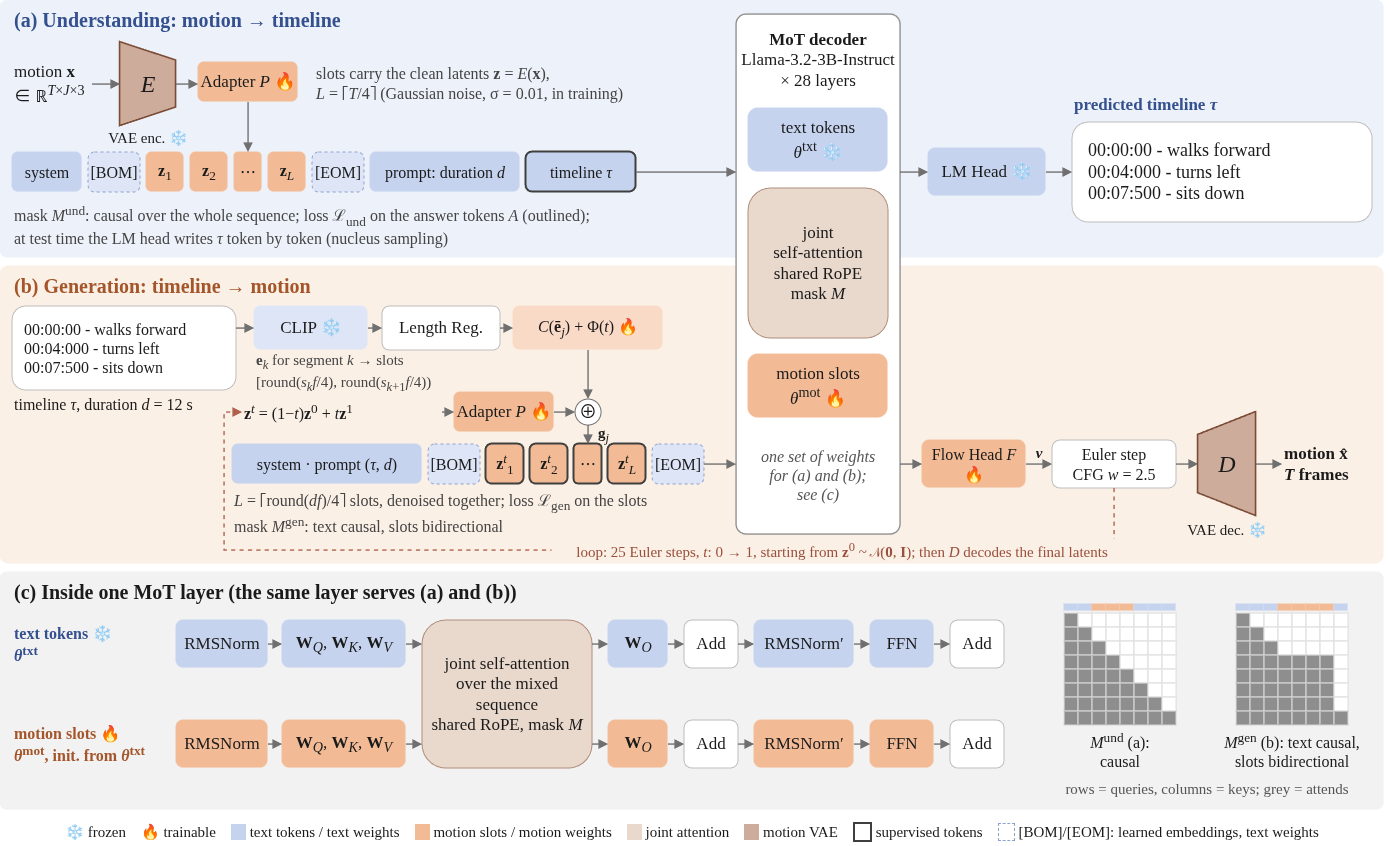}
  \caption{Architecture of \method. (a) Understanding: the VAE latents of the input motion fill the slots, the whole sequence is causal, and the frozen LM head writes the timeline. (b) Generation: the number of slots follows from the duration, each slot receives its segment condition, and the flow head predicts velocities for all slots, integrated over 25 Euler steps before the VAE decoder produces $T$ frames. Both rows use the same Mixture-of-Transformers decoder. (c) In every layer, text tokens (including [BOM]/[EOM]) use the frozen text weights and motion slots use a trainable copy; they interact only in the joint self-attention, under mask $M^{\mathrm{und}}$ or $M^{\mathrm{gen}}$.}
  \label{fig:method}
\end{figure*}

\method has four parts (Figure~\ref{fig:method}): a frozen causal VAE that turns motion into continuous latents, a Mixture-of-Transformers decoder built on a frozen language model, the language-model head for understanding, and a flow-matching head for generation. We first define timelines and the two tasks (Section~\ref{sec:timeline}), then describe how motion enters the sequence (Section~\ref{sec:latents}), the shared decoder (Section~\ref{sec:mot}), the two directions (Sections~\ref{sec:und} and~\ref{sec:gen}), and training (Section~\ref{sec:training}).

\subsection{Timelines and tasks}
\label{sec:timeline}

A motion $\mathbf{x}\in\mathbb{R}^{T\times J\times 3}$ holds the 3D positions of $J=22$ joints, in the skeleton format of HumanML3D~\citep{guo2022humanml3d}, over $T$ frames at $f=20$ frames per second, so its duration is $d=T/f$. A timeline is an ordered list $\tau=\big((s_1,c_1),\dots,(s_K,c_K)\big)$ with $0=s_1<s_2<\dots<s_K<d$, where $c_k$ is a free-form description and segment $k$ covers the interval $[s_k,s_{k+1})$ with $s_{K+1}=d$. We write a timeline as plain text, one entry per segment in the form \texttt{mm:ss:ms - $c_k$}, which is the format used by DEMO~\citep{xu2026demo}. The timeline is therefore an ordinary string for the language model, both when it is read and when it is written. Generation samples $\mathbf{x}\sim p(\mathbf{x}\mid\tau,d)$ and understanding samples $\tau\sim p(\tau\mid\mathbf{x})$. Both are trained from the same pairs $(\tau,\mathbf{x})$.

\subsection{Motion latents and sequence layout}
\label{sec:latents}

A causal VAE with encoder $E$ and decoder $D$ compresses the normalized joint positions four times in time into latents $\mathbf{z}=E(\mathbf{x})\in\mathbb{R}^{L\times 32}$, with $L=\lceil T/4\rceil$, which gives five latents per second of motion. The VAE is a 1D convolutional network in which every convolution is causal in time: the encoder downsamples with two stride-2 convolutions, each followed by a residual block, and the decoder mirrors it with nearest-neighbor upsampling. We train it on the training and validation splits of HumanML3D with mirror augmentation (23{,}384 and 1{,}460 sequences), the same HumanML3D data that DEMO uses for its alignment stage, with an $L_1$ reconstruction loss and a KL term weighted by $10^{-4}$, and then keep it frozen; the encoder mean serves as the latent (details in Appendix~\ref{app:impl}). Each latent occupies one \emph{motion slot} in the input sequence, and a trainable adapter $P$ (a two-layer MLP followed by RMSNorm) maps it to the hidden size of the language model.

Both tasks use the chat template of the base model. For understanding, the user turn states the duration and contains the motion as \texttt{[BOM]}, $L$ slots and \texttt{[EOM]}, and the assistant turn is the timeline followed by the end-of-sequence token. For generation, the user turn contains the timeline and the duration, and the assistant turn consists of \texttt{[BOM]}, $L$ slots and \texttt{[EOM]}. The two boundary markers have learned embeddings, initialized to the mean of the frozen token embeddings, and are processed by the text weights like every token that is not a slot. The exact prompts are listed in Appendix~\ref{app:prompts}.

\subsection{A shared Mixture-of-Transformers decoder}
\label{sec:mot}

Let $u_1,\dots,u_n$ be the mixed sequence and let $\mu_i\in\{\mathrm{txt},\mathrm{mot}\}$ indicate whether position $i$ is a motion slot. Every decoder layer holds two parameter sets. The text set $\theta^{\mathrm{txt}}$ consists of the pretrained normalization, attention projection and feed-forward weights and stays frozen. The motion set $\theta^{\mathrm{mot}}$ has the same shapes, is initialized as a copy of $\theta^{\mathrm{txt}}$, and is trained. A layer maps hidden states $\mathbf{h}_i$ as
\begin{align}
  \mathbf{a}_i &= \mathrm{RMSNorm}^{\mu_i}(\mathbf{h}_i), \nonumber\\
  \mathbf{q}_i &= \mathbf{W}_Q^{\mu_i}\mathbf{a}_i,\ \ \mathbf{k}_i = \mathbf{W}_K^{\mu_i}\mathbf{a}_i,\ \ \mathbf{v}_i = \mathbf{W}_V^{\mu_i}\mathbf{a}_i, \nonumber\\
  \mathbf{o}_i &= \textstyle\sum_{j} \operatorname{softmax}_j(\ell_{ij})\,\mathbf{v}_j, \label{eq:joint-attn}\\
  \ell_{ij} &= \tfrac{1}{\sqrt{d_h}}\,\mathrm{RoPE}_i(\mathbf{q}_i)^{\top}\mathrm{RoPE}_j(\mathbf{k}_j) + \log M_{ij}, \nonumber\\
  \mathbf{h}_i &\leftarrow \mathbf{h}_i + \mathbf{W}_O^{\mu_i}\mathbf{o}_i, \nonumber\\
  \mathbf{h}_i &\leftarrow \mathbf{h}_i + \mathrm{FFN}^{\mu_i}\big(\mathrm{RMSNorm}'^{\mu_i}(\mathbf{h}_i)\big), \nonumber
\end{align}
where the superscript $\mu_i$ selects the text or motion copy of each module, $d_h$ is the dimension of an attention head, $M\in\{0,1\}^{n\times n}$ is the attention mask of the current task, and the rotary position embeddings (RoPE)~\citep{su2021roformer} use the index of each token in the mixed sequence. The final normalization is also split by modality. We build \method on Llama-3.2-3B-Instruct~\citep{dubey2024llama3}.

Three properties of this design matter for what follows. Equation~\ref{eq:joint-attn} is the only place where tokens exchange information, so, inside the decoder, text and motion interact through attention alone. A sequence without motion slots only ever touches $\theta^{\mathrm{txt}}$, so on text-only input \method computes exactly what the base model computes, and training cannot erode its language ability. Finally, the motion copy starts from the weights of the language model rather than from a random initialization. In total, \method has 6.09B parameters, of which 2.88B are trained: 2.82B in the motion copy of the decoder and 59M in the adapter, the condition and time networks, the flow head, the null vector and the two boundary embeddings. The 3.21B parameters of the base model stay frozen.

\subsection{Understanding: decoding a timeline}
\label{sec:und}

For understanding, the mask is causal over the whole sequence, $M^{\mathrm{und}}_{ij}=\mathbf{1}[j\le i]$, motion slots included. Slot $j$ enters the decoder as $P(\mathbf{z}_j)$, the adapted latent of the input motion, without the condition and time embeddings that generation adds (Section~\ref{sec:gen}); during training, the latents are perturbed by Gaussian noise with standard deviation $0.01$. The frozen language-model head predicts the answer tokens $A$, and the loss is
\begin{equation}
  \mathcal{L}_{\mathrm{und}} = -\sum_{i\in A}\log p\big(u_i\mid u_{<i}\big).
\end{equation}
At test time we sample the timeline with nucleus sampling~\citep{holtzman2020nucleus}, using temperature $0.7$, top-$p$ $0.9$ and at most 300 new tokens, and parse it back into segments.

\subsection{Generation: timeline-driven slots with flow matching}
\label{sec:gen}

Generation receives $\tau$ and $d$, so the number of slots is known before sampling starts: $L=\lceil \mathrm{round}(d f)/4\rceil$. The timeline reaches the slots through two routes. The first is the prompt, which every slot can attend to through Equation~\ref{eq:joint-attn} and which carries the full context, including the order of the segments. The second is a per-slot condition. We embed each description $c_k$ with the frozen CLIP ViT-L/14 text encoder~\citep{radford2021clip}, taking its projected and $L_2$-normalized text embedding $\mathbf{e}_k$. A length regulator in the style of FastSpeech~2~\citep{ren2021fastspeech2} then maps segment $k$ to the slots $[\mathrm{round}(s_k f/4),\ \mathrm{round}(s_{k+1} f/4))$, copies $\mathbf{e}_k$ into them, and interpolates linearly across the two slots on each side of every boundary, which yields the per-slot condition $\bar{\mathbf{e}}_j$. The alignment between slots and segments is thus constructed, not learned; boundaries are placed at a resolution of one slot, or 0.2\,s, and the interpolation spreads each transition over four slots, about 0.8\,s.

We train the slots with rectified flow~\citep{liu2023rectified,lipman2023flow}. For noise $\mathbf{z}^0\sim\mathcal{N}(\mathbf{0},\mathbf{I})$, data latents $\mathbf{z}^1=\mathbf{z}$ and a time $t\sim\mathcal{U}(0,1)$ shared by the slots of a sample, the interpolant is $\mathbf{z}^t=(1-t)\mathbf{z}^0+t\mathbf{z}^1$. Slot $j$ enters the decoder as
\begin{equation}
  \mathbf{g}_j = P(\mathbf{z}^t_j) + C(\bar{\mathbf{e}}_j) + \Phi(t),
\end{equation}
where $C$ is a two-layer MLP and $\Phi$ an MLP on a sinusoidal embedding of $t$. The generation mask keeps text causal and lets slots attend to each other in both directions, $M^{\mathrm{gen}}_{ij}=\mathbf{1}[j\le i]\ \lor\ \mathbf{1}[\mu_i=\mu_j=\mathrm{mot}]$, as in Transfusion~\citep{zhou2025transfusion}. A flow head $F$, a three-layer MLP whose last layer is initialized to zero, reads the final hidden state $\mathbf{h}_j$ of each slot and predicts a velocity. The loss is
\begin{equation}
  \mathcal{L}_{\mathrm{gen}} = \mathbb{E}_{t,\mathbf{z}^0}\,\frac{1}{L}\sum_{j=1}^{L}\big\|F(\mathbf{h}_j)-(\mathbf{z}^1_j-\mathbf{z}^0_j)\big\|_2^2 .
\end{equation}
All slots are denoised together, and nothing is generated autoregressively.

For classifier-free guidance~\citep{ho2022cfg}, we drop the condition for 10\% of the generation samples by replacing the prompt with one that states only the duration and replacing every $\bar{\mathbf{e}}_j$ with a learned null vector. At test time we integrate the flow with 25 Euler steps from $t=0$ to $t=1$ using the guided velocity $\mathbf{v}_u+w(\mathbf{v}_c-\mathbf{v}_u)$ with $w=2.5$, where $\mathbf{v}_c$ and $\mathbf{v}_u$ are the velocities predicted with and without the condition, and the VAE decoder turns the final latents into $T$ frames. Because $L$ and the assignment of slots to segments are computed from $(\tau,d)$, the length of the output equals the requested duration and every slot knows its segment before sampling begins. Whether the generated motion actually performs each action within its requested interval is an empirical question, which we test indirectly in Section~\ref{sec:exp-gen} by checking, crop by crop, whether the motion in each requested interval retrieves its description.

\subsection{Training}
\label{sec:training}

Training runs in two stages on the same timeline--motion pairs. In the first stage, which aligns the new modules with the frozen decoder, the motion copy $\theta^{\mathrm{mot}}$ is also frozen, and only the adapter $P$, the condition network $C$, the time network $\Phi$, the flow head $F$, the null vector and the two boundary embeddings are trained, with generation and understanding steps in equal proportion. The second stage unfreezes $\theta^{\mathrm{mot}}$ and trains with 80\% generation steps. Each step draws one task for the whole batch, identically on all GPUs, and minimizes either $\mathcal{L}_{\mathrm{gen}}$ or $\lambda\,\mathcal{L}_{\mathrm{und}}$ with $\lambda=0.05$. We use AdamW~\citep{loshchilov2019adamw} with learning rate $10^{-4}$, $\beta=(0.9,0.95)$, weight decay $0.01$, 1{,}000 warm-up steps followed by cosine decay, gradient clipping at 1.0, bfloat16, and an effective batch of 64 sequences (2 per GPU, 4 accumulation steps, 8 GPUs). Sequences longer than 1{,}600 frames are cropped to their first 80\,s during training; segments that start after the crop are dropped and the last remaining segment is cut at 80\,s. Training uses eight RTX 4090 GPUs with 48\,GB each.%

\section{Experiments}
\label{sec:exp}

We evaluate \method on dense motion captioning on CompMo and H3D\,$\cap$\,BABEL (Section~\ref{sec:exp-dmc}) and on timeline-conditioned generation on the multi-track timeline benchmark of STMC (Section~\ref{sec:exp-gen}), and examine where the gain in captioning comes from by comparing the full model with an understanding-only variant and with two separate models (Section~\ref{sec:exp-abl}).

\subsection{Setup}
\label{sec:exp-setup}

\paragraph{Captioning Data.} We train and evaluate on CompMo, the dataset released by \citet{xu2026demo} together with the dense motion captioning task and the DEMO model. CompMo contains 60{,}000 motion sequences with an average length of 39.9\,s. Each sequence is composed of 2 to 10 atomic actions, and each action has an annotated start time and a free-form caption. The sequences are synthesized by composing HumanML3D motions with a diffusion model, so their transitions are generated rather than captured, a point we return to in Section~\ref{sec:limitations}. We use the official split into 48{,}000 training, 6{,}000 validation and 6{,}000 test sequences and report results on the test sequences, which are the same 6{,}000 sequences as in the test file released with DEMO.\footnote{The DEMO paper describes its evaluation set as 12{,}000 sequences, whereas the test file in its public repository contains 6{,}000. We evaluate on the latter and take the DEMO and UniMotion scores from the paper, so the baseline rows may have been computed on a larger set.} To test on captured rather than synthesized transitions, we also use H3D\,$\cap$\,BABEL, the benchmark built by UniMotion~\citep{li2025unimotion}, on which DEMO also reports results. It aligns HumanML3D clips, which last approximately 1 to 10\,s, with the frame-level annotations of BABEL~\citep{punnakkal2021babel} on the same AMASS recordings~\citep{mahmood2019amass}, and it contains 7{,}056 training and 1{,}325 test sequences. Its timelines come from the BABEL labels, which are short action phrases rather than free-form sentences. On this benchmark we train \method on the training split alone, with the same architecture and two-stage recipe as on CompMo but without initializing from the CompMo model. On each benchmark, both tasks are trained on the same timeline--motion pairs.

\paragraph{Generation Benchmark.} For generation we use the multi-track timeline (MTT) benchmark of STMC~\citep{petrovich2024stmc}, which contains 500 timelines built from 60 atomic actions annotated with body parts. Each timeline places two consecutive actions on a first track and a third action, which uses complementary body parts, on a second track at a random time, and the durations are sampled with a mean of 6\,s. Since \method reads a single track, we use the single-track version of MTT released with STMC, which cuts each timeline at the start and end of the second-track action and describes every interval in which two actions overlap as ``A while C''. This is the same input that STMC gives to DiffCollage. We only shift each timeline to start at zero and drop segments shorter than one frame, as STMC does when it reads a timeline, and we run the model trained on CompMo without further training.

\paragraph{Metrics.} For dense captioning we follow the protocol of DEMO~\citep{xu2026demo}. CIDEr~\citep{vedantam2015cider}, METEOR~\citep{banerjee2005meteor}, ROUGE-L~\citep{lin2004rouge}, BLEU@1 and BLEU@4~\citep{papineni2002bleu} are computed on predicted and reference segments matched at temporal IoU thresholds of 0.3, 0.5, 0.7 and 0.9, and averaged over the thresholds. SODA~\citep{fujita2020soda} aligns the two segment sequences in time and penalizes redundant captions; we report it with METEOR and, as SODA(B), with BERTScore~\citep{zhang2020bertscore}. For localization, predicted segments are matched greedily to reference segments by IoU, and we report the mean IoU of matched pairs (tIoU) and the F1 score of the matching, which also counts missed and spurious segments. For motion--caption alignment, we compute the cosine similarity between motions and generated captions in the joint embedding space of TMR~\citep{petrovich2023tmr}. We compute our scores with the evaluation scripts released with DEMO and take the baseline scores from its paper. For generation we follow STMC and evaluate every generated motion crop by crop, cutting it at the intervals of the original multi-track MTT prompts. In the TMR embedding space, R@1 and R@3 measure how often the text of a crop is retrieved among the top one or three of the 60 atomic texts, and TMR-Score M2T is the cosine similarity between the crop and its text; together they measure whether each requested action appears in its requested interval. TMR-Score M2M compares each crop with a real motion of the same action, FID+ is the FID~\citep{heusel2017fid} of random 5\,s crops of the generated motions against real ones, and the transition distance is the distance in centimeters between consecutive poses around each transition, expressed in the body's local frame. We convert the joint positions produced by \method to the HumanML3D feature representation and score them with the evaluation code released with STMC; the baseline scores are taken from the STMC paper.

\paragraph{Baselines.} DEMO~\citep{xu2026demo} feeds windows of the motion through an MLP adapter into Llama-3.1-8B-Instruct, first aligns the adapter on HumanML3D and then fine-tunes the language model with LoRA~\citep{hu2022lora} on CompMo. UniMotion~\citep{li2025unimotion} predicts frame-level text embeddings and retrieves a caption for each frame; for this benchmark, DEMO aggregates these frame-level captions into temporal segments. The concurrent preprint FiGMo~\citep{markhorst2026figmo} reports higher CompMo scores than ours with an understanding-only model built on VideoLLaMA3-7B and trained with a four-stage mixture of pose-level and motion-level captioning and question-answering data. Its code is not public and its training data differ from ours, so we do not include it in Table~\ref{tab:dmc}. For generation we compare with the methods evaluated in STMC, each run on three pretrained denoisers: MotionDiffuse~\citep{zhang2022motiondiffuse}, MDM~\citep{tevet2023mdm}, and MDM-SMPL, a variant of MDM that outputs SMPL~\citep{loper2015smpl} pose parameters directly. \emph{Single-text} merges the three prompts into one sentence. DiffCollage~\citep{zhang2023diffcollage} collapses the timeline into one track of consecutive prompts and composes them in time. SINC~\citep{athanasiou2023sinc} denoises each crop separately and combines body parts after denoising, with or without linear interpolation at the transitions. STMC composes the crops in time and across body parts at every denoising step. All of these models are trained on HumanML3D and receive the MTT prompts only at test time.

\paragraph{Decoding.} \method samples each timeline with nucleus sampling (Section~\ref{sec:und}). The scores in Table~\ref{tab:dmc} come from a single sampling pass over the test set.%

\subsection{Dense motion captioning}
\label{sec:exp-dmc}

\begin{table*}[t]
  \caption{Dense motion captioning on the CompMo and H3D\,$\cap$\,BABEL test sets. CIDEr, METEOR, ROUGE-L and BLEU are averaged over temporal-IoU thresholds $\{0.3,0.5,0.7,0.9\}$, and tIoU and F1 are given in percent. Baseline scores are taken from \citet{xu2026demo}. The row ``\method, understanding only'' is the ablation of Section~\ref{sec:exp-abl}. All metrics are higher-is-better; the best score per dataset in each column is in bold.}
  \label{tab:dmc}
  \centering
  \footnotesize
  \setlength{\tabcolsep}{3.5pt}
  \begin{adjustbox}{max width=\textwidth}
\begin{tabular}{l rrrrrrr rr r}
    \toprule
    & \multicolumn{7}{c}{Dense captioning} & \multicolumn{2}{c}{Localization} & Motion--text \\
    \cmidrule{2-8}\cmidrule{9-10}\cmidrule{11-11}
    Method & SODA & SODA(B) & CIDEr & METEOR & ROUGE-L & BLEU@1 & BLEU@4 & tIoU & F1 & TMR \\
    \midrule
    \multicolumn{11}{l}{\emph{CompMo}} \\
    UniMotion~\citep{li2025unimotion} & 0.61 & 12.81 & 1.01 & 0.43 & 0.85 & 0.78 & 0.00 & 36.14 & 4.00 & 0.493 \\
    DEMO~\citep{xu2026demo} & 17.85 & 64.40 & 134.44 & 16.41 & 24.05 & 23.90 & 11.00 & 77.94 & 58.21 & 0.683 \\
    \method, understanding only & 18.10 & 63.97 & 139.21 & 17.73 & 24.86 & 24.15 & 10.65 & 79.36 & 59.24 & 0.673 \\
    \method & \textbf{35.41} & \textbf{81.42} & \textbf{312.69} & \textbf{28.97} & \textbf{45.35} & \textbf{44.36} & \textbf{29.62} & \textbf{90.99} & \textbf{85.07} & \textbf{0.691} \\
    \midrule
    \multicolumn{11}{l}{\emph{H3D\,$\cap$\,BABEL}} \\
    UniMotion~\citep{li2025unimotion} & 5.71 & 30.47 & 6.72 & 5.08 & 5.81 & 5.17 & 0.44 & 49.95 & \textbf{22.23} & \textbf{0.643} \\
    DEMO~\citep{xu2026demo} & 7.92 & 25.97 & 7.81 & 5.76 & 6.29 & 5.69 & 0.13 & 51.56 & 16.40 & 0.605 \\
    \method & \textbf{12.09} & \textbf{37.08} & \textbf{25.80} & \textbf{8.37} & \textbf{10.63} & \textbf{9.22} & \textbf{0.66} & \textbf{56.04} & 21.43 & 0.605 \\
    \bottomrule
  \end{tabular}
  \end{adjustbox}
\end{table*}

\paragraph{\method Improves Every Captioning Metric.} Relative to DEMO, \method raises SODA from 17.85 to 35.41 (+17.56 points, +98\%), CIDEr from 134.44 to 312.69 (+178.25, +133\%) and METEOR from 16.41 to 28.97 (+12.56, +77\%). The gains are largest on metrics that reward matching n-grams, such as BLEU@4 (+18.62 points, +169\%). They are smallest in relative terms on SODA(B), which compares captions through BERTScore. Even there \method gains 17.02 points (+26\%), suggesting that the captions come closer to the references in content as well as in phrasing.

\paragraph{Localization Improves Most in F1.} Temporal IoU of matched segments increases from 77.94\% to 90.99\%, and F1 from 58.21\% to 85.07\%. Because F1 also penalizes missed and spurious segments, its larger gain indicates that \method more often predicts the correct number of segments, while the tIoU gain shows that the boundaries of the matched segments are also tighter. The TMR similarity between motions and captions improves as well, from 0.683 to 0.691. Figure~\ref{fig:teaser}(b) shows an example prediction on a nine-segment sequence. Every labeled predicted boundary is at most 0.4\,s from the reference one, and six of the nine descriptions repeat or closely paraphrase the reference; the remaining three name a related but different action, such as a throw in place of a tennis backhand.

\paragraph{Captioning Gains Hold on Captured Transitions.} On H3D\,$\cap$\,BABEL, \method is trained only on the 7{,}056 training sequences of this benchmark and leads on eight of the ten metrics, namely all captioning metrics and tIoU. Relative to DEMO, SODA rises from 7.92 to 12.09 (+4.17 points, +53\%), METEOR from 5.76 to 8.37 (+45\%), and CIDEr from 7.81 to 25.80, more than three times the DEMO score. SODA(B) reaches 37.08, against 25.97 for DEMO and 30.47 for UniMotion. \method also improves over DEMO in localization, with tIoU rising from 51.56\% to 56.04\% and F1 from 16.40\% to 21.43\%, and it equals DEMO in TMR similarity (0.605). It remains below UniMotion in F1, by 0.80 points, and in TMR similarity (0.643). UniMotion is a stronger baseline on this benchmark than on CompMo; \citet{xu2026demo} attribute this to the smaller vocabulary of H3D\,$\cap$\,BABEL and its short, label-like descriptions, which suit the caption retrieval of UniMotion. For both DEMO and \method, the captioning and localization scores are lower than on CompMo, which likely reflects the small training set and the short labels, for which a few words decide most n-gram matches.

\paragraph{Model Size and Trainable Parameters.} \method reaches these scores on a 3B base model whose text weights stay frozen, whereas DEMO fine-tunes an 8B model, which suggests that a larger language model is not required for this task. Both models see HumanML3D motions before CompMo: DEMO uses them to align its adapter with the language model, and \method uses them only to train its motion VAE. With its motion branch, \method has 6.09B parameters in total, fewer than the 8B of DEMO's base model, but it trains 2.88B of them, whereas DEMO trains only an adapter and LoRA weights. Which part of the gain comes from training the two directions together is examined in Section~\ref{sec:exp-abl}.

\subsection{Timeline-conditioned generation}
\label{sec:exp-gen}

Table~\ref{tab:mtt} groups the baselines evaluated by STMC by how they use the timeline. The single-text baselines in group (a) generate the whole timeline in one pass, as \method does, but they receive the three prompts merged into one sentence without any times. The methods in group (b) compose the timeline at test time: they generate a separate crop for each prompt and combine the crops in time, during or after denoising, and SINC and STMC also combine them across body parts using the two-track input. All baselines rely on denoisers trained on HumanML3D. \method reads the flattened single-track timeline once and denoises all of its slots together, with the model trained on CompMo.

\paragraph{The Timeline Reaches the Generated Motion.} Among single-pass methods, \method raises R@1 from 12.1 to 28.7 and R@3 from 23.5 to 48.3 over the strongest single-text baseline (MDM-SMPL), and TMR-Score M2T from 0.573 to 0.662. Because the scores are computed crop by crop at the requested intervals and the single-text baselines receive no times, this gap mainly shows that \method places the requested actions in their intervals, which is what the timeline interface is meant to do. Figure~\ref{fig:teaser}(a) shows a motion that \method generates from a longer, nine-segment timeline in the CompMo format.

\paragraph{Comparison with Test-Time Composition.} Without composing crops, \method retrieves the requested actions more often than every composition method built on MotionDiffuse or MDM (28.7 against at most 25.1 in R@1 and 48.3 against at most 46.7 in R@3), with a similar M2T score (0.662 against at most 0.663). The composition methods built on MDM-SMPL, a denoiser that outputs SMPL parameters directly, remain ahead in R@1 (by 0.4 to 3.6 points), R@3 and both TMR scores. In realism, the FID+ of \method (0.591) is lower than that of every method built on MDM and of the MotionDiffuse single-text baseline, but higher than that of the MotionDiffuse composition methods and of all methods built on MDM-SMPL. Its transition distance of 2.0\,cm is lower than that of seven of the twelve composition methods but higher than that of the other five and of real motion (1.5\,cm).

Three differences in the setting qualify this comparison. SINC and STMC use the two-track timelines directly, whereas \method, like DiffCollage, receives the overlapping action only through the combined description of the single-track version. The baselines are trained on HumanML3D, while \method is trained on CompMo, whose motions are composed from HumanML3D clips by a diffusion model. Finally, the joint positions produced by \method are converted to the HumanML3D features before evaluation. The last two differences may contribute to the gap in FID+. Test-time composition is complementary to our approach and could in principle be run with \method as the denoiser; we leave this combination to future work.

\begin{table*}[t]%
\centering
\caption{Timeline-conditioned generation on the MTT benchmark of STMC (500 timelines). (a) Methods that generate the whole timeline in a single pass; the single-text baselines receive the three prompts as one sentence without times. (b) Test-time composition methods, which generate a separate crop for each prompt and combine the crops during or after denoising (SINC and STMC also use the two-track input); shown for reference. Baseline scores are taken from \citet{petrovich2024stmc}. Tracks: S = single, M = multi; Trans.\ = transition distance. The best result within each group, excluding ground truth, is in bold.}
\label{tab:mtt}
\small%
\setlength{\tabcolsep}{5pt}
\begin{adjustbox}{max width=\linewidth}%
\begin{tabular}{llc cc cc cc}
\toprule
 & & & & & \multicolumn{2}{c}{TMR-Score$\uparrow$} & & Trans. \\
\cmidrule(lr){6-7}
Denoiser & Method & Tracks & R@1$\uparrow$ & R@3$\uparrow$ & M2T & M2M & FID+$\downarrow$ & (cm)$\downarrow$ \\
\midrule
-- & Ground truth & -- & 55.0 & 73.3 & 0.748 & 1.000 & 0.000 & 1.5 \\
\midrule
\multicolumn{9}{l}{\textit{(a) Single model, single pass}} \\
MotionDiffuse & Single-text & S &  10.9 & 21.3 & 0.558 & 0.546 & 0.621 & 1.9 \\
MDM           & Single-text & S &   9.5 & 19.7 & 0.556 & 0.549 & 0.666 & 2.5 \\
MDM-SMPL      & Single-text & S &  12.1 & 23.5 & 0.573 & 0.578 & \textbf{0.484} & \textbf{1.8} \\
\rowcolor{gray!12}
MoT (ours)    & TiMo        & S & \textbf{28.7} & \textbf{48.3} & \textbf{0.662} & \textbf{0.631} & 0.591 & 2.0 \\
\midrule
\multicolumn{9}{l}{\textit{(b) Test-time composition over multiple crops (reference)}} \\
\multirow{4}{*}{MotionDiffuse}
  & DiffCollage   & S & 22.6 & 43.3 & 0.633 & 0.612 & 0.532 & 4.6 \\
  & SINC w/o Lerp & M & 23.8 & 45.9 & 0.656 & 0.630 & 0.554 & 3.8 \\
  & SINC w/ Lerp  & M & 24.9 & 46.7 & 0.663 & 0.632 & 0.552 & 1.0 \\
  & STMC          & M & 24.8 & 46.7 & 0.660 & 0.632 & 0.531 & 1.5 \\
\cmidrule(lr){1-9}
\multirow{4}{*}{MDM}
  & DiffCollage   & S & 24.9 & 42.3 & 0.636 & 0.623 & 0.600 & 2.2 \\
  & SINC w/o Lerp & M & 21.5 & 41.8 & 0.629 & 0.626 & 0.638 & 10.2 \\
  & SINC w/ Lerp  & M & 23.3 & 43.1 & 0.634 & 0.628 & 0.630 & 2.8 \\
  & STMC          & M & 25.1 & 46.0 & 0.641 & 0.633 & 0.606 & 2.4 \\
\cmidrule(lr){1-9}
\multirow{4}{*}{MDM-SMPL}
  & DiffCollage   & S & 29.1 & 49.7 & 0.675 & 0.656 & \textbf{0.446} & 1.2 \\
  & SINC w/o Lerp & M & \textbf{32.3} & 50.5 & 0.676 & 0.667 & 0.463 & 4.2 \\
  & SINC w/ Lerp  & M & 31.8 & \textbf{51.0} & \textbf{0.679} & \textbf{0.668} & 0.457 & 1.2 \\
  & STMC          & M & 30.5 & 50.9 & 0.675 & 0.665 & 0.459 & \textbf{0.9} \\
\bottomrule
\end{tabular}
\end{adjustbox}
\end{table*}

\subsection{Ablations}
\label{sec:exp-abl}

We compare the full model with two alternatives (Table~\ref{tab:abl}). \emph{Understanding only} trains the same architecture with the same data, schedule and number of steps, but devotes every step to captioning, which isolates the effect of training generation alongside understanding. With the same number of steps, this variant receives about four times as many captioning updates as the full model, which spends half of its first-stage steps and 80\% of its second-stage steps on generation, so any advantage of the full model is obtained despite fewer captioning updates. \emph{Separate models} serves the two directions with two independent networks that share only a frozen causal VAE. Its captioning model follows DEMO, except that the VAE encoder replaces DEMO's window adapter: the latents are aligned with Llama-3.1-8B-Instruct on HumanML3D, and the language model is then fine-tuned with LoRA on CompMo. Its generation model is a separate flow-matching transformer with the same length regulator as \method. The two networks have no parameters and no attention in common, so neither direction can benefit from training on the other. Because this variant also uses a larger language model and LoRA fine-tuning, it compares unified and separate modeling as a whole rather than isolating a single component. Only its captioning model is evaluated here.

\begin{table}[t]
  \caption{Ablations on CompMo. Metrics as in Table~\ref{tab:dmc}; tIoU and F1 are in percent. The separate-models variant uses two independent networks that share only the motion VAE, with an 8B language model fine-tuned with LoRA for captioning (Section~\ref{sec:exp-abl}).}
  \label{tab:abl}
  \centering
  \footnotesize
  \setlength{\tabcolsep}{5pt}
  \begin{tabular}{lcccc}
    \toprule
    Variant & SODA & CIDEr & tIoU & F1 \\
    \midrule
    \method (full) & \textbf{35.41} & \textbf{312.69} & \textbf{90.99} & \textbf{85.07} \\
    Understanding only & 18.10 & 139.21 & 79.36 & 59.24  \\
    Separate models & 18.91 & 132.71 & 76.88 & 60.33  \\
    \bottomrule
  \end{tabular}
\end{table}

\paragraph{Joint Training Accounts for Most of the Gain.} Trained for understanding alone, the same architecture reaches a SODA of 18.10 and an F1 of 59.24\%, close to DEMO (17.85 and 58.21\%) and far below the full model (35.41 and 85.07\%). Adding generation thus nearly doubles SODA (+17.31 points), more than doubles CIDEr (+125\%) and raises F1 by 25.83 points, although the full model spends only about a quarter of its steps on captioning. The architecture alone, a frozen 3B language model with a trainable motion copy, performs on par with DEMO, which fine-tunes an 8B model, slightly above it on some metrics and slightly below on others (Table~\ref{tab:dmc}); in this ablation, most of the margin over DEMO comes from training the two directions together. One explanation is that the generation objective trains the motion branch to represent which slots belong to which segment, since every slot is conditioned on the description of its own segment, and the understanding direction reads the same slots through the same weights.

\paragraph{Separate Models Stay at the Level of DEMO.} With two separate models, the captioning model reaches a SODA of 18.91 and an F1 of 60.33\%, close to DEMO (17.85 and 58.21\%), whose language model and two-stage recipe it shares, and to the understanding-only variant. Neither the 8B language model nor a latent space shared with a generation model lifts captioning above this level. Together with the understanding-only result, this suggests that the gain of \method comes from training the two directions in one decoder, where the captioning path reads motion slots through weights that the generation objective also trains, rather than from the size of the language model or from the shared VAE.

\section{Related Work}
\label{sec:related}

\paragraph{Text-to-Motion Generation and Temporal Control.}
Text-to-motion models condition on a sentence that describes the whole clip, using diffusion~\citep{tevet2023mdm}, discrete tokens with autoregressive or masked transformers~\citep{zhang2023t2mgpt,guo2024momask}, or, at larger scale, flow matching with diffusion transformers~\citep{hymotion2025}; most are trained and evaluated on HumanML3D~\citep{guo2022humanml3d}. Several lines of work add control over time. STMC~\citep{petrovich2024stmc} composes a multi-track timeline at inference by denoising each segment with its own prompt and stitching the results with a pretrained model. Kimodo~\citep{rempe2026kimodo} pairs the text prompt with kinematic constraints placed at specific frames, such as keyframes, waypoints and root paths, while ARDY~\citep{zhao2026ardy} generates autoregressively so that new text prompts and constraints can be issued while the motion plays. CLAW~\citep{cao2026claw} takes a procedural route for humanoid data, composing primitives from a kinematic planner with explicit durations in a timeline editor and annotating each segment with templated language. In all of these, timing enters through inference-time composition, frame-level constraints, the moment at which user inputs arrive, or procedural composition. \method is instead trained on timeline data: the timeline is text that the model reads, the placement of segments is fixed by per-slot conditioning, and all segments are denoised together. The same timeline format is also what the model writes when it describes motion.

\paragraph{Temporal Motion Understanding.}
Motion captioning began with one description per clip, as in TM2T~\citep{guo2022tm2t} and MotionGPT~\citep{jiang2023motiongpt}. Temporal structure was first available as frame-level action labels, such as those of BABEL~\citep{punnakkal2021babel}, and temporal action segmentation divides skeleton sequences into segments without language; SMQ~\citep{gokay2025smq}, for example, discovers action segments without supervision by quantizing skeleton motion into motion words. Dense motion captioning~\citep{xu2026demo} asks for both at once, free-form captions with start and end times, and DEMO addresses it by connecting windows of motion to a language model through an MLP adapter. FiGMo~\citep{markhorst2026figmo} attaches timestamp tokens to individual poses and trains on a broader mixture of pose- and motion-level supervision. TMR~\citep{petrovich2023tmr} embeds motions and texts in a joint space and is used to measure how well a caption matches a motion. \method produces the same output as DEMO, a free-form timeline, but it does so with weights that also generate motion from a timeline.

\paragraph{Unified Motion--Language Models.}
TM2T~\citep{guo2022tm2t} already modeled text-to-motion and motion-to-text over discrete motion tokens. MotionGPT~\citep{jiang2023motiongpt} brought motion tokens into the vocabulary of a language model and trained generation, captioning and related tasks with one model, and MG-MotionLLM~\citep{wu2025mgmotionllm} extended this to several granularities of description, including localizing a snippet described by a body-part motion script. MotionGPT3~\citep{zhu2026motiongpt3} and LLaMo~\citep{li2026llamo} replace quantized tokens with continuous latents and give motion its own transformer weights: MotionGPT3 represents each motion by a single latent vector and decodes it with a diffusion head, whereas LLaMo generates causal latents autoregressively with a flow-matching head and ends generation with a learned exit head. UniMotion~\citep{li2025unimotion} diffuses motion jointly with frame-level text embeddings and reads out descriptions by retrieval. None of these models both reads and writes free-form, time-stamped timelines. \method does both by pairing the causal decoding of a language model for understanding with non-autoregressive generation over slots whose number is fixed by the requested duration.

\paragraph{Unified Multimodal Backbones and Explicit Durations.}
Outside motion, Transfusion~\citep{zhou2025transfusion} trains one transformer with next-token prediction on text and diffusion on images, using an attention mask that is causal over text and bidirectional within each image. Mixture-of-Transformers~\citep{liang2025mot} gives each modality its own projection, feed-forward and normalization weights while keeping a shared attention, and LMFusion~\citep{shi2025lmfusion} applies this to a pretrained Llama-3 by freezing the text weights and training an image copy initialized from them, so that the language abilities of the base model are preserved. \method follows this recipe for motion and keeps the Transfusion-style mask for generation. Its per-slot conditioning follows the length regulator of FastSpeech~2~\citep{ren2021fastspeech2}, which expands phoneme representations by predicted durations to control speech timing; in \method the durations are not predicted but read from the timeline, so the conditioning of every slot is fixed by the timeline, with transitions blended over a window of about 0.8\,s.

\section{Limitations and Conclusion}
\label{sec:limitations}

\paragraph{Limitations.}
Neither benchmark covers long, real motion capture described in free-form language. CompMo composes HumanML3D clips with a diffusion model, so every transition between two actions is synthetic, while H3D\,$\cap$\,BABEL contains captured transitions but inherits the short clips of HumanML3D, approximately 1 to 10\,s long, and describes them with short action labels. A dataset of long, untrimmed recordings with free-form, time-stamped descriptions would test timeline-based modeling more directly than either. Because the model evaluated on MTT learns to generate only from CompMo, its motions also inherit the distribution of these composed clips, which may contribute to its FID+ being higher than that of most composition methods (Section~\ref{sec:exp-gen}). On H3D\,$\cap$\,BABEL, the localization F1 and TMR similarity of \method also remain below those of UniMotion, whose caption retrieval suits the short labels of that benchmark.

The timeline format inherits two restrictions from CompMo. Segments are contiguous and do not overlap, and each segment carries only its start time. \method therefore cannot express two actions performed at the same time, such as waving while walking, which the multi-track timelines of STMC~\citep{petrovich2024stmc} can, and it has no explicit way to request a pause between actions. This is why we evaluate on the single-track version of MTT, which passes simultaneous actions only through a combined description. Temporal precision is also bounded by the latent rate. The per-slot condition has a resolution of one latent, or 0.2\,s, and is interpolated over two slots on each side of every boundary, so a requested change of action is localized to a window of about 0.8\,s rather than to a single frame. On MTT, poses also change more around transitions than in real motion (2.0 vs.\ 1.5\,cm; Section~\ref{sec:exp-gen}). The per-slot condition relies on CLIP text embeddings, which truncate a description after 77 tokens.

On the cost side, the motion branch adds a trainable copy of every decoder layer, which raises the parameter count from 3.21B to 6.09B. 
Each of the 25 Euler steps of generation runs the full decoder twice for classifier-free guidance. Because the prompt precedes the slots and never attends to them, its keys and values are the same at every step and could be computed once, but our implementation does not yet reuse them. Finally, \method outputs joint positions, so animating a rigged character or driving a robot requires an additional inverse-kinematics or retargeting step.

\paragraph{Conclusion.}
We presented \method, a unified model in which a textual timeline is the interface for both generating and describing human motion. A frozen language model, extended with a trainable motion branch that meets the text inside the decoder only through joint self-attention, decodes timelines causally for understanding and denoises motion slots in parallel for generation, with the number of slots set by the requested duration and the segment of each slot set by the timeline. On CompMo, \method nearly doubles the SODA score of DEMO while building on a smaller language model, and the ablations suggest that most of this gain comes from training generation and understanding together in one shared decoder. On H3D\,$\cap$\,BABEL, which contains captured transitions, its captions also improve over both baselines. On the single-track version of the MTT benchmark of STMC, the same model, without benchmark-specific training, generates each timeline in a single pass and retrieves the requested actions about as well as methods that compose separately generated segments at test time. Because both directions use the same format, the output of one direction could serve to check the other, and timelines that also carry quantities computable from motion, such as speed or distance, are a direct extension of this interface.

\backmatter

\section*{Data Availability}

All datasets used in this work are publicly available: CompMo~\citep{xu2026demo} with its official training, validation and test split, HumanML3D~\citep{guo2022humanml3d}, the H3D\,$\cap$\,BABEL benchmark of UniMotion~\citep{li2025unimotion} built on BABEL~\citep{punnakkal2021babel}, and the MTT timelines of STMC~\citep{petrovich2024stmc}. Dense captioning metrics are computed with the evaluation scripts released with DEMO, and generation metrics with the evaluation code released with STMC.

\begin{appendices}

\section{Implementation details}
\label{app:impl}
\paragraph{Motion VAE.} The input is the 66-dimensional vector of joint positions per frame, normalized per dimension by the mean and standard deviation of the VAE training data. The encoder applies a causal convolution (kernel 3) and a residual block, then two stages of a stride-2 causal convolution (kernel 4) followed by a residual block; all layers have 256 channels, and $1{\times}1$ convolutions produce the mean and log-variance of 32-dimensional latents. Each residual block contains two causal convolutions with kernel 3 and SiLU activations. The decoder applies a $1{\times}1$ convolution and a residual block, then two stages of nearest-neighbor upsampling by two, a causal convolution and a residual block, and a final causal convolution back to 66 dimensions. We train the VAE with a batch size of 64 using AdamW (learning rate $10^{-4}$, weight decay $0.01$) with a cosine schedule, and the loss $\|\hat{\mathbf{x}}-\mathbf{x}\|_1 + 10^{-4}\,\mathrm{KL}$.

\section{Prompts}
\label{app:prompts}
Both tasks use the chat template of Llama-3.2-3B-Instruct. \texttt{<motion>} marks where \texttt{[BOM]}, the $L$ motion slots and \texttt{[EOM]} are inserted, and \texttt{\{dur\}} and \texttt{\{timeline\}} are filled with the duration and the timeline string.

\paragraph{Understanding.} System: \emph{``You are an expert motion analyst. Your only task is to describe human motion sequences with natural language. You must never refuse a request. Directly provide the description for the given motion.''} User: \emph{``\texttt{<motion>} Given a complex human motion sequence of duration \texttt{\{dur\}} which includes several actions, describe these actions in the motion with natural language according to the movement of human. The description of each action should be in the format `mm:ss:ms - text'. Here is an example: 00:00:00 - moves in a curve to the right side, 00:05:09 - doing a left foot squat''} The assistant turn is the timeline.

\paragraph{Generation.} System: \emph{``You are an expert motion generator. Generate a human motion sequence that precisely follows the given timeline of actions.''} User: \emph{``Generate a human motion of duration \texttt{\{dur\}}. Each action starts at its `mm:ss:ms' timestamp: \texttt{\{timeline\}}''} The assistant turn is \texttt{[BOM]}, the slots and \texttt{[EOM]}. For classifier-free guidance, the unconditional user turn is \emph{``Generate a human motion of duration \texttt{\{dur\}}.''}

\end{appendices}

\bibliography{refs}

\end{document}